\documentclass[conference]{IEEEtran}
\IEEEoverridecommandlockouts

\usepackage{booktabs}
\usepackage{multirow}
\usepackage{array}
\usepackage{makecell}
\usepackage{helvet}
\usepackage[table]{xcolor}
\newcolumntype{L}[1]{>{\raggedright\arraybackslash}m{#1}}

\usepackage{xurl}
\providecommand{\href}[1]{#1}
\usepackage{graphicx}
\usepackage{caption}
\usepackage[caption=false,font=footnotesize]{subfig}
\usepackage{placeins}

\def\BibTeX{{\rm B\kern-.05em{\sc i\kern-.025em b}\kern-.08em
    T\kern-.1667em\lower.7ex\hbox{E}\kern-.125emX}}

\usepackage[most]{tcolorbox}
\definecolor{findingborder}{RGB}{0,120,120}
\definecolor{findingbg}{RGB}{248,250,255}

\newtcolorbox{findingbox}{
  enhanced,
  breakable,
  colback=findingbg,
  colframe=findingborder,
  boxrule=0.8pt,
  arc=2mm,
  left=6pt,
  right=6pt,
  top=5pt,
  bottom=5pt,
  width=\linewidth,
  before skip=6pt,
  after skip=6pt
}

\begin{document}

\title{Do Instruct and CoT Always Help?\\
Task-Dependent Model Selection and Adaptation of
Open-Source LLMs for Biomedical Tasks}

\author{
\IEEEauthorblockN{
Zhe Li\textsuperscript{1,2\#},
Kun Feng\textsuperscript{2,3\#},
Xiaoyi Guo\textsuperscript{4},
Hongyu Liu\textsuperscript{2},
Yijie Ding\textsuperscript{5},
Shuolin Xiao\textsuperscript{6},
Zhao Li\textsuperscript{2*}\thanks{%
\textsuperscript{\#}
Equal contribution.
\textsuperscript{*}
Corresponding author.
\href{Corresponding to lizhao@suat-sz.edu.cn }}
\IEEEauthorblockA{
\textsuperscript{1}Southern University of Science and Technology, Shenzhen, Guangdong, PR China\\
\textsuperscript{2}Faculty of Computer Science and Artificial Intelligence, \\Shenzhen University of Advanced Technology, Shenzhen 518107, China\\
\textsuperscript{3}Nanjing University, Nanjing 210023, China\\
\textsuperscript{4}Li Ka Shing Faculty of Medicine, The University of Hong Kong, Hong Kong SAR, China\\
\textsuperscript{5}Yangtze Delta Region Institute (Quzhou), \\University of Electronic Science and Technology of China, Quzhou 324000, China\\
\textsuperscript{6}Ralph O'Connor Sustainable Energy Institute, Johns Hopkins University, Baltimore, MD 21218, USA\\}}
}

\maketitle


\begin{abstract}

Large language models (LLMs) are often selected under the assumption that instruction-tuned (Instruct) models or Chain-of-Thought (CoT)-oriented configurations consistently improve task adaptation. However, whether this assumption holds across heterogeneous biomedical tasks remains underexplored. In this study, we conduct 243 evaluation combinations by comparing 27 Base, Instruct, and CoT-oriented configurations derived from 9 open-weight LLMs across three biomedical tasks—medical question answering (QA), evidence-based biomedical question answering,and multi-document biomedical summarization—under
zero-shot inference, few-shot prompting, and fine-tuning settings. Our results show that Base models often remain competitive and can even outperform Instruct and CoT-oriented configurations in certain settings. The best-performing configuration varies across tasks and adaptation strategies, suggesting that model selection should depend on task–adaptation alignment rather than fixed preferences for Instruct or CoT-oriented models.
Specifically, CoT-oriented prompting performs better on reasoning-intensive QA in few-shot scenarios, whereas Base models show stronger post-tuning performance for evidence-based
biomedical QA. For biomedical summarization, Instruct and CoT-oriented configurations show stronger adaptation after finetuning. These findings challenge the assumption of universally
effective Instruct/CoT-oriented adaptation and highlight the need for task-oriented LLM selection in biomedical applications.
\end{abstract}


\section{Introduction}
Large language models (LLMs)  have demonstrated strong performance in biomedical reasoning and generation tasks~\cite{b1,b2,b3}. Instruction tuning and Chain-of-Thought (CoT) prompting are widely used to enhance task adaptation~\cite{b4,b5}. Recent approaches, including MedPrompt, MedAgents, and MedRAG, further improve medical question answering through prompting, collaborative reasoning, and evidence grounding ~\cite{medprompt2023,medagents2024,medrag2024}. However, it remains unclear whether the relative advantages of Instruct and CoT-related configurations over Base models persist across heterogeneous biomedical tasks and adaptation settings.

Biomedical tasks differ in their requirements for medical knowledge,
evidence judgment, reasoning, and text generation. The effectiveness of model configurations and adaptation strategies may therefore vary across tasks. Prior studies have evaluated LLMs across biomedical tasks~\cite{b3} and compared instruction-tuned and Base models on mathematical and domain-shifted benchmarks~\cite{b6}. Building on these studies, we examined the relative performance of different configurations across biomedical tasks and adaptation settings to identify task-dependent patterns in model selection and adaptation.

To this end, we evaluated 27 configurations derived from 9 open-weight LLMs in three representative biomedical tasks: medical QA(MedQA~\cite{b7}), evidence-based biomedical QA(PubMedQA~\cite{b8}), and multi-document biomedical summarization (MS$^2$~\cite{b9}).  We conducted 243 experimental evaluations under zero-shot inference, few-shot prompting, and fine-tuning settings.

Specifically, our goal was to answer the following three research questions.

\begin{itemize}
  \item \textbf{Q1:} Which  model configuration (Base, Instruct, or
  CoT-related) should be selected for different biomedical tasks
  under fine-tuning?
  \item \textbf{Q2:} Which model configuration can more effectively
  leverage limited demonstrations across biomedical tasks under
  few-shot prompting?
  \item \textbf{Q3:} How do different biomedical tasks vary in their
 reliance on zero-shot inference, few-shot prompting, and fine-tuning?
\end{itemize}

The main contributions are summarized as follows:

\begin{itemize}
  \item We conducted an empirical evaluation of Base, Instruct, and CoT-related configurations across three biomedical tasks and adaptation settings.
  \item We identified task-dependent differences in model configuration preferences and adaptation effectiveness, challenging the assumption that Instruct or CoT-related configurations are universally superior.
  \item We provided practical guidance for task-oriented biomedical LLM selection based on task characteristics, model configurations, and adaptation strategies.
\end{itemize}

\section{Related Work}
\subsection{LLM Evaluation for Biomedical Tasks}

Prior studies compared LLMs with fine-tuned BERT/BART baselines across biomedical tasks~\cite{b3}, evaluated instruction-tuned LLMs on clinical and biomedical tasks~\cite{b10}, and extended evaluation to broader medical applications~\cite{b11}. Their findings indicated
task-dependent differences in model performance.

\subsection{Task-dependent Evaluation of LLMs}

Prior studies investigated zero-shot and few-shot performance of biomedical LLMs~\cite{b3,b10}, alongside task-specific fine-tuning~\cite{b3}. However, these evaluations did not directly address whether the relative performance of Base, Instruct, and CoT-related
configurations remained consistent across biomedical tasks and adaptation settings. We examined this question by comparing configuration rankings and adaptation gains within each model group under zero-shot inference,few-shot prompting, and fine-tuning.

\section{Biomedical Task-oriented Selection and Adaptation Benchmark}
\subsection{Experimental Settings}

\textbf{Models:}
We evaluated open-weight LLMs ranging from 1B to 32B parameters, including Llama 3.1~\cite{b16}, Llama 3.2~\cite{llama32}, and Qwen2.5/3~\cite{b17,b18}. These models are selected for three reasons: (1) open weights enable reproducible fine-tuning and evaluation;(2) diverse model families and scales support comparative analysis; and (3) the availability of Base and Instruct variants enables controlled comparisons across model configurations. Together, they provide a representative testbed for studying task-dependent model selection and adaptation.

\textbf{Datasets and Metrics:}
To support task-oriented evaluation of LLMs on biomedical tasks, three representative datasets are selected as summarized in Table~\ref{tab:dataset_statistics}: MedQA for Medical QA, PubMedQA for Evidence-based biomedical QA,and MS$^2$ for multi-document biomedical summarization.We used accuracy for MedQA and PubMedQA and ROUGE-L for
MS$^2$~\cite{b3,b19}, comparing configuration performance within each task across adaptation settings.

\begin{table}[htbp]
\centering
\caption{Statistics of benchmark datasets.}
\label{tab:dataset_statistics}
\renewcommand{\arraystretch}{1.25}
\footnotesize
\setlength{\tabcolsep}{2.5pt}
\begin{tabular}{@{}llcccc@{}}
\toprule
\textbf{Dataset} & \textbf{Task Type} & \textbf{Train} & \textbf{Test} & \textbf{Output} & \textbf{Metric} \\
\midrule
MedQA    & Medical QA        & 10178 & 1273 & A--E         & Accuracy. \\
PubMedQA & Evidence-based QA    & 450   & 500  & Yes/No/Maybe & Accuracy. \\
MS$^2$   & Multi-doc.Summary.  & 14191 & 2021 & Summary      & ROUGE-L \\
\bottomrule
\end{tabular}
\end{table}

\textbf{Adaptation Settings:}
We mainly evaluated two adaptation settings: fine-tuning and few-shot prompting,along with a cross-task comparison. Fine-tuning used task-specific training data, while few-shot prompting provided demonstrations without parameter updates. Since our goal was task-oriented model selection, we focused on final performance after adaptation rather than improvement over baseline alone. A cross-task comparison further examined how different biomedical tasks benefited from each adaptation strategy.

\subsection{Experiment Design}
The 27 configurations were compared under zero-shot inference, few-shot prompting, and fine-tuning. All configurations used the same data splits and task-specific metrics, with consistent decoding and evaluation procedures within each task. Statistical significance was assessed using paired $t$-tests ($p<0.05$).

\textbf{Fine-tuning experiment.}
All configurations were fine-tuned on the corresponding training set and evaluated on the same official test set. Fine-tuning was performed using LoRA~\cite{b20} with rank $r=32$, alpha $\alpha=64$, and dropout $=0.05$. The learning rate was set to $1\times10^{-4}$ ,with a per-device batch size of 2 and 8 gradient accumulation steps. These hyperparameters were held constant across configurations within each task to control for differences in tuning hyperparameters. We compared the post-tuning performance of Base, Instruct, and CoT-related configurations within each task.

\textbf{Few-shot prompting experiment.}
All configurations were evaluated using the same 5-shot protocol. For each dataset, we randomly sampled 5 demonstrations from the training set using a fixed seed. The selected demonstrations, their order, prompt template,test samples, and decoding settings were held constant
across configurations. Following prior BioNLP evaluations~\cite{b3}, we adopted a 5-shot setting to compare how different configurations leveraged limited demonstrations without parameter updates.

\textbf{Cross-task strategy comparison.}
We compared the average performance of the 27 configurations under zero-shot inference, few-shot prompting, and fine-tuning within each task to quantify how strongly each biomedical task depended on adaptation.

\begin{figure*}[!t]
\centering
\includegraphics[width=\textwidth,height=0.30\textheight,keepaspectratio]{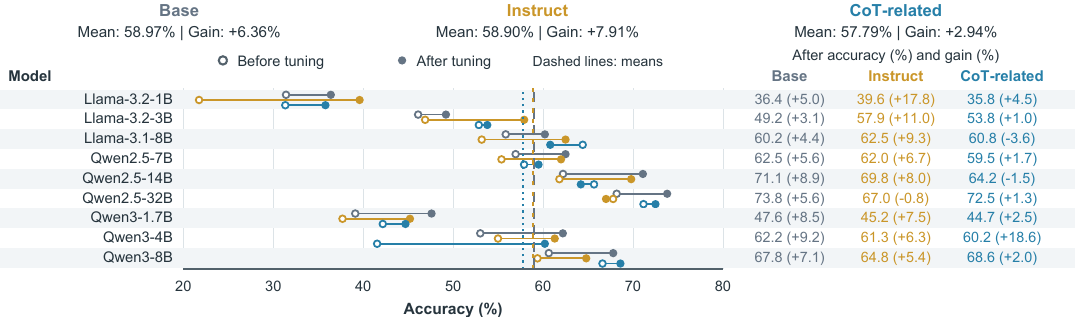}
\caption{Fine-tuning results on MedQA. Base models rank first in 5/9 families and achieve the highest average accuracy, while Instruct models rank first in 3/9 families with the largest average gain. CoT-related configurations rank first in only 1/9 family and perform worst in 5/9 families.}
\label{fig:finetune_medqa}
\end{figure*}

\begin{figure*}[!t]
\centering
\subfloat[PubMedQA (Accuracy)]{\includegraphics[width=0.49\textwidth]{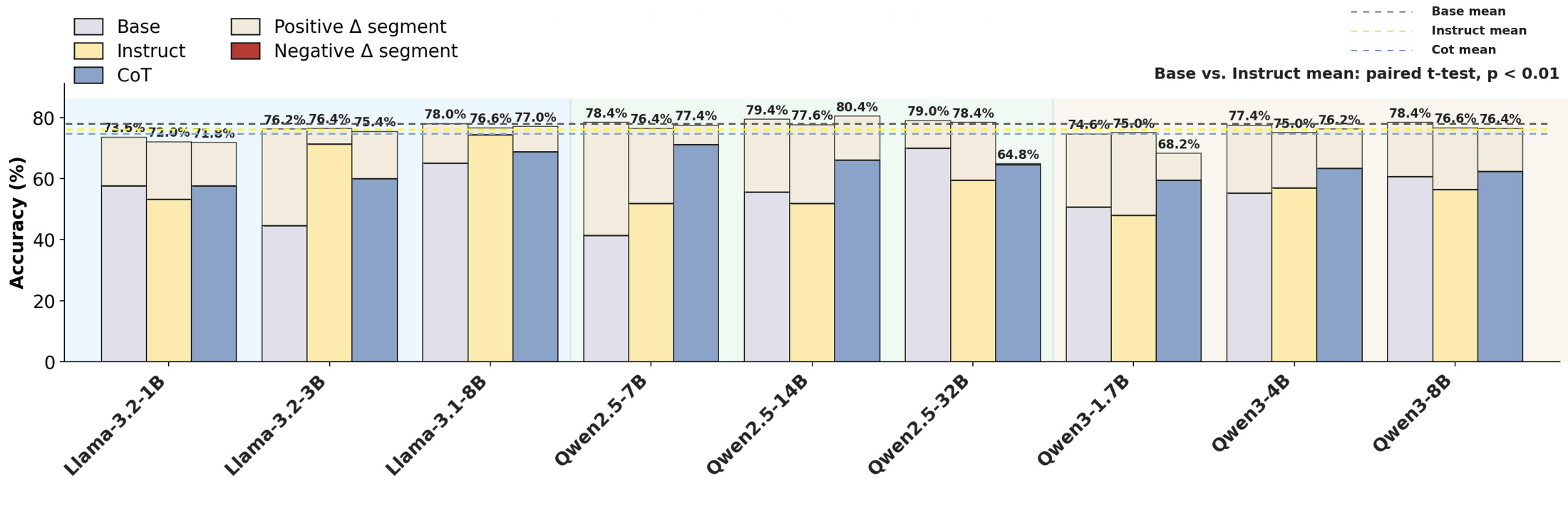}%
\label{fig:finetune_pubmedqa}}
\hfill
\subfloat[MS$^2$ (ROUGE-L)]{\includegraphics[width=0.49\textwidth]{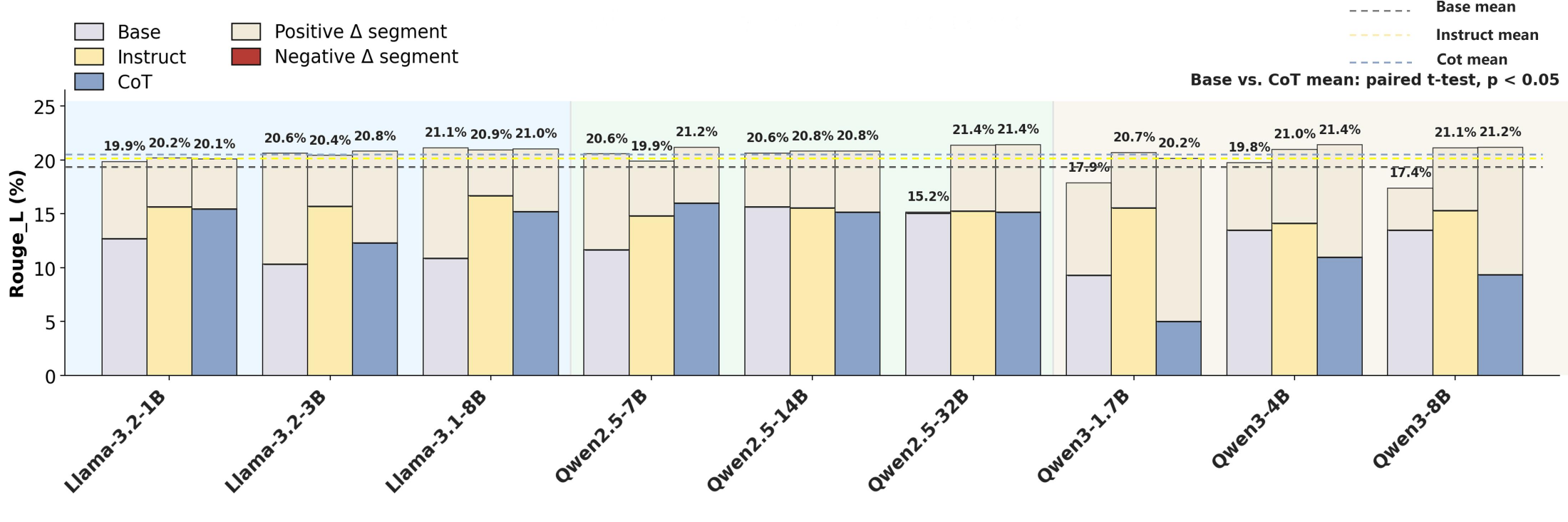}%
\label{fig:finetune_ms}}
\caption{Fine-tuning results on (a) PubMedQA and (b) MS$^2$.
\textbf{(a)} Base models achieve the highest average accuracy (77.22\%) and rank first in 6/9 families, significantly outperforming Instruct models ($p<0.01$); CoT-related configurations rank first in only 1/9 family. \textbf{(b)} CoT-related configurations achieve the highest average ROUGE-L and rank first or tie for first in 6/9 families ($p<0.05$), whereas Base models rank first in only 1/9 families with the lowest average ROUGE-L.}
\label{fig:finetune_pmqa_ms2}
\end{figure*}

\section{Experiment Results}
The experimental results show that the relative performance of Base, Instruct, and CoT-related configurations varies across biomedical tasks and adaptation settings.

\begin{findingbox} 
\textbf{\emph{Finding 1:}} No configuration is universally optimal after fine-tuning: medical QA favors Base/Instruct, evidence-based QA favors Base, and multi-document summarization favors Instruct/CoT configurations.
\end{findingbox}

Figs.~\ref{fig:finetune_medqa} and~\ref{fig:finetune_pmqa_ms2} show task-dependent post-tuning rankings. For MedQA, Base configurations
achieve the highest average accuracy (58.97\%) and rank first in 5/9 model groups, closely followed by Instruct configurations (58.90\%), which show the largest average gain (7.91\%). For PubmedQA, Base configurations achieve 77.22\% average accuracy, rank first in 6/9 groups, and significantly outperform Instruct configurations ($p<0.01$). For MS$^2$, CoT-related configurations achieve the highest average ROUGE-L, rank first or tie for first in 6/9 groups, and significantly outperform Base configurations ($p<0.05$).

These rankings suggest that instruction tuning and CoT-related configurations do not confer a consistent advantage after task-specific fine-tuning.

\begin{table*}[!t]
\centering
\caption{After few-shot prompting, CoT-related configurations remain strongest on MedQA, achieving the highest average score and ranking best in 8/9 model groups; in contrast, Base models obtain both the highest average few-shot scores and the largest gains on PubMedQA and MS$^2$. On MS$^2$, Base and Instruct models significantly outperform CoT-related configurations under few-shot prompting ($p<0.05$).}
\label{tab:fewshot_all_datasets}
\begingroup
\tiny
\renewcommand{\arraystretch}{0.92}
\setlength{\tabcolsep}{5.8pt}
\setlength{\aboverulesep}{0.35ex}
\setlength{\belowrulesep}{0.50ex}
\resizebox{0.97\textwidth}{!}{
\begin{tabular}{llccc ccc ccc}
\toprule
\multirow{2}{*}{Model} & \multirow{2}{*}{Setting}
& \multicolumn{3}{c}{MedQA Acc.}
& \multicolumn{3}{c}{PubMedQA Acc.}
& \multicolumn{3}{c}{MS$^2$ ROUGE-L} \\
\cmidrule(lr){3-5} \cmidrule(lr){6-8} \cmidrule(lr){9-11}
& & 0-shot & 5-shot & $\Delta$
& 0-shot & 5-shot & $\Delta$
& 0-shot & 5-shot & $\Delta$ \\
\midrule

\multirow{3}{*}{Llama-3.2-1B}
& Base & \cellcolor{yellow!25}31.42 & 26.63 & -4.79 & \cellcolor{yellow!25}57.60 & \cellcolor{blue!20}67.00 & \cellcolor{green!20}+9.40 & 12.68 & 13.30 & \cellcolor{green!20}+0.62 \\
& Instruct & 21.75 & 31.74 & \cellcolor{green!20}+9.99 & 53.20 & 45.80 & -7.40 & \cellcolor{yellow!25}15.66 & \cellcolor{blue!20}14.90 & -0.76 \\
& CoT-related & 31.34 & \cellcolor{blue!20}33.94 & +2.60 & \cellcolor{yellow!25}57.60 & 55.20 & -2.40 & 15.46 & 4.05 & -11.41 \\
\midrule

\multirow{3}{*}{Llama-3.2-3B}
& Base & 46.11 & 43.12 & -2.99 & 44.60 & 71.20 & \cellcolor{green!20}+26.60 & 10.36 & 15.84 & \cellcolor{green!20}+5.48 \\
& Instruct & 46.89 & 48.00 & \cellcolor{green!20}+1.11 & \cellcolor{yellow!25}71.40 & \cellcolor{blue!20}73.80 & +2.40 & \cellcolor{yellow!25}15.73 & \cellcolor{blue!20}16.61 & +0.88 \\
& CoT-related & \cellcolor{yellow!25}52.86 & \cellcolor{blue!20}52.16 & -0.70 & 60.00 & 58.40 & -1.60 & 12.30 & 8.05 & -4.25 \\
\midrule

\multirow{3}{*}{Llama-3.1-8B}
& Base & 55.85 & 53.57 & -2.28 & 65.00 & \cellcolor{blue!20}76.40 & \cellcolor{green!20}+11.40 & 10.87 & 17.13 & \cellcolor{green!20}+6.26 \\
& Instruct & 53.18 & 55.93 & \cellcolor{green!20}+2.75 & \cellcolor{yellow!25}74.40 & 75.40 & +1.00 & \cellcolor{yellow!25}16.70 & 17.01 & +0.31 \\
& CoT-related & \cellcolor{yellow!25}64.41 & \cellcolor{blue!20}64.41 & 0.00 & 68.80 & 60.20 & -8.60 & 15.22 & \cellcolor{blue!20}17.62 & +2.40 \\
\midrule

\multirow{3}{*}{Qwen2.5-7B}
& Base & 56.95 & 56.00 & -0.95 & 41.40 & \cellcolor{blue!20}69.00 & \cellcolor{green!20}+27.60 & 11.66 & \cellcolor{blue!20}17.58 & \cellcolor{green!20}+5.92 \\
& Instruct & 55.38 & 55.07 & -0.31 & 51.80 & 63.40 & +11.60 & 14.84 & 15.77 & +0.93 \\
& CoT-related & \cellcolor{yellow!25}57.89 & \cellcolor{blue!20}57.97 & \cellcolor{green!20}+0.08 & \cellcolor{yellow!25}71.20 & 63.60 & -7.60 & \cellcolor{yellow!25}16.00 & 16.31 & +0.31 \\
\midrule

\multirow{3}{*}{Qwen2.5-14B}
& Base & 62.22 & 63.07 & +0.85 & 55.60 & 55.20 & -0.40 & \cellcolor{yellow!25}15.64 & \cellcolor{blue!20}18.80 & \cellcolor{green!20}+3.16 \\
& Instruct & 61.82 & 63.32 & \cellcolor{green!20}+1.50 & 51.80 & 67.60 & \cellcolor{green!20}+15.80 & 15.58 & 17.35 & +1.77 \\
& CoT-related & \cellcolor{yellow!25}65.67 & \cellcolor{blue!20}66.61 & +0.94 & \cellcolor{yellow!25}66.00 & \cellcolor{blue!20}69.00 & +3.00 & 15.19 & 16.46 & +1.27 \\
\midrule

\multirow{3}{*}{Qwen2.5-32B}
& Base & 68.19 & 67.87 & -0.32 & \cellcolor{yellow!25}70.00 & 63.80 & -6.20 & 15.05 & \cellcolor{blue!20}20.46 & \cellcolor{green!20}+5.41 \\
& Instruct & 67.79 & 68.03 & +0.24 & 59.40 & \cellcolor{blue!20}65.20 & \cellcolor{green!20}+5.80 & \cellcolor{yellow!25}15.28 & 17.24 & +1.96 \\
& CoT-related & \cellcolor{yellow!25}71.17 & \cellcolor{blue!20}72.51 & \cellcolor{green!20}+1.34 & 64.60 & 59.60 & -5.00 & 15.17 & 16.36 & +1.19 \\
\midrule

\multirow{3}{*}{Qwen3-1.7B}
& Base & 39.12 & 42.26 & \cellcolor{green!20}+3.14 & 50.60 & 62.20 & \cellcolor{green!20}+11.60 & 9.32 & 14.17 & +4.85 \\
& Instruct & 37.70 & 33.46 & -4.24 & 48.00 & 48.60 & +0.60 & \cellcolor{yellow!25}15.58 & 15.98 & +0.40 \\
& CoT-related & \cellcolor{yellow!25}42.18 & \cellcolor{blue!20}44.83 & +2.65 & \cellcolor{yellow!25}59.40 & \cellcolor{blue!20}68.40 & +9.00 & 5.04 & \cellcolor{blue!20}16.52 & \cellcolor{green!20}+11.48 \\
\midrule

\multirow{3}{*}{Qwen3-4B}
& Base & 53.02 & \cellcolor{blue!20}56.25 & \cellcolor{green!20}+3.23 & 55.20 & \cellcolor{blue!20}63.20 & \cellcolor{green!20}+8.00 & 13.47 & \cellcolor{blue!20}17.58 & \cellcolor{green!20}+4.11 \\
& Instruct & \cellcolor{yellow!25}54.99 & 55.62 & +0.63 & 57.00 & \cellcolor{blue!20}63.20 & +6.20 & \cellcolor{yellow!25}14.12 & 15.04 & +0.92 \\
& CoT-related & 41.55 & 36.06 & -5.49 & \cellcolor{yellow!25}63.40 & 57.60 & -5.80 & 11.00 & 10.77 & -0.23 \\
\midrule

\multirow{3}{*}{Qwen3-8B}
& Base & 60.64 & 61.90 & \cellcolor{green!20}+1.26 & 48.00 & 62.60 & \cellcolor{green!20}+14.60 & 13.47 & 15.13 & \cellcolor{green!20}+1.66 \\
& Instruct & 59.38 & 59.23 & -0.15 & 56.40 & 48.40 & -8.00 & \cellcolor{yellow!25}15.32 & \cellcolor{blue!20}16.12 & +0.80 \\
& CoT-related & \cellcolor{yellow!25}66.61 & \cellcolor{blue!20}67.00 & +0.39 & \cellcolor{yellow!25}62.40 & \cellcolor{blue!20}74.00 & +11.60 & 9.33 & 9.65 & +0.32 \\
\midrule

\multirow{3}{*}{Average}
& Base & 52.61 & 52.30 & -0.32 & 54.22 & \cellcolor{blue!20}65.62 & \cellcolor{green!20}+11.40 & 12.50 & \cellcolor{blue!20}16.67 & \cellcolor{green!20}+4.16 \\
& Instruct & 50.99 & 52.27 & \cellcolor{green!20}+1.28 & 58.16 & 61.27 & +3.11 & \cellcolor{yellow!25}15.42 & 16.22 & +0.80 \\
& CoT-related & \cellcolor{yellow!25}54.85 & \cellcolor{blue!20}55.05 & +0.20 & \cellcolor{yellow!25}63.71 & 62.89 & -0.82 & 12.75 & 12.87 & +0.12 \\
\midrule
\multicolumn{11}{l}{\textit{Note: On MS$^2$, Base and Instruct significantly outperform CoT-related configurations in 5-shot prompting ($p<0.05$).}} \\
\bottomrule
\end{tabular}}
\endgroup
\end{table*}

\begin{findingbox}
\textbf{\emph{Finding 2:}} Few-shot performance is task-dependent: CoT-related configurations suit reasoning-intensive medical QA,whereas Base models are more robust for evidence-based QA and summarization.
\end{findingbox}

For few-shot prompting, Table~\ref{tab:fewshot_all_datasets} shows clear task-dependent effects. On MedQA, CoT-related configurations achieve the highest average 5-shot accuracy of 55.05\% and rank best in 8/9 model groups, suggesting that explicit reasoning demonstrations benefit reasoning-intensive medical QA. In contrast, Base models perform best on PubMedQA, reaching 65.62\% average accuracy with the largest gain of +11.40\%, while CoT-related configurations decline by 0.82\%. On MS$^2$, Base models also achieve the highest average ROUGE-L of 16.67 and the largest gain of +4.16\%, and Base/Instruct models significantly outperform CoT-related configurations ($p<0.05$). 

\begin{findingbox}
\textbf{\emph{Finding 3:}} Fine-tuning performs best, but its gains are task dependent: Evidence-based QA and summarization benefit from task-specific training, while medical QA already shows competitive zero-shot performance.
\end{findingbox}

Across the 27 configurations, fine-tuning yields the best final performance on all tasks, improving over zero-shot inference by 5.73\% for MedQA, 16.64\% for PubmedQA and 6.73\% ROUGE-L points for MS$^2$. And MedQA already shows competitive zero-shot performance, with only a 0.39\% average gain from 5-shot prompting.

\begin{figure}[!t]
\centering
\includegraphics[width=0.98\columnwidth]{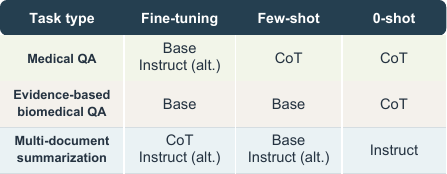}
\captionsetup{justification=raggedright,singlelinecheck=false}
\caption{Task-oriented model selection guide. No universal optimal model exists.The optimal configuration emerges from task--adaptation alignment.}
\label{fig:suggestion}
\end{figure}

Finally, we summarize a task-oriented model selection guide in Fig.~\ref{fig:suggestion}, presenting the top-choice configurations under each adaptation strategy and the optimal recommendations per task.

\section{Discussion}

\subsection{How Can These Findings Guide Model Selection?}
Our findings suggest that model configurations selection should account for both the task type and the adaptation strategy.

For medical QA, Base and Instruct configurations are competitive choices for fine-tuning, whereas CoT-related configurations lead under few-shot prompting. 

For evidence-based biomedical QA, Base models lead under both fine-tuning and few-shot prompting. 

For multi-document biomedical summarization, Instruct and CoT-related configurations are preferable after fine-tuning, whereas Base configurations achieve the highest average performance under 5-shot prompting. 

For new tasks, these patterns can guide candidate selection. Notably, Base configurations remain competitive or best-performing in many evaluated settings, highlighting the importance of including them in model selection.

\subsection{When Does Adaptation Hurt?}
On medical QA, performance declines after LoRA fine-tuning in CoT-related configurations, such as Llama-3.1-8B CoT-related configuration, may be associated with changes in reasoning or answer-format behavior. Prior work has shown that fine-tuning can affect CoT reasoning faithfulness~\cite{b21}. Under few-shot prompting, Qwen2.5-32B-Base declined on evidence-based biomedical QA. Label bias from yes-skewed demonstrations is one possible explanation, consistent with prior findings on prompt-induced label bias~\cite{b13}. On multi-document biomedical summarization, Llama-3.2-1B-Instruct also showed a performance decline. Lengthy demonstrations may have increased context-processing demands, given known limitations in long-context utilization and susceptibility to irrelevant information~\cite{b22}.

Overall, these findings suggest that effective adaptation may require alignment among task characteristics, model configuration, demonstration design, and training-data format.

\subsection{Limitations and Future Directions}
This study covers three biomedical tasks using open-weight LLMs ranging from 1B to 32B parameters. It does not evaluate specialized post-training methods such as Balanced Fine-Tuning (BFT), which uses token- and sample-level reweighting for biomedical knowledge alignment~\cite{b24}. Future work could examine whether the observed task-dependent patterns persist under BFT and generalize to additional tasks, model families, and larger models.

\section{CONCLUSION}
This study evaluated Base, Instruct, and CoT-related configurations across three biomedical tasks under zero-shot inference, few-shot prompting, and fine-tuning. The results showed that Instruct and CoT-related configurations did not consistently outperform Base configurations. Configuration preferences varied across tasks under both fine-tuning and few-shot prompting. Fine-tuning yielded the highest average performance on all three tasks, although gains over zero-shot inference differed by task. These findings support biomedical LLM selection based on task requirements and adaptation strategy rather than a fixed preference for Instruct or CoT-related configurations.

\section{STATEMENT}
This study uses publicly available biomedical datasets without personally identifiable health information. Results and model outputs are for research purposes and should not be used as clinical evidence or treatment advice.

\section*{Acknowledgment}
This work was supported by the Department of Education of Guangdong Province, China, under Grant 2025ZDZX2065.
\bibliographystyle{IEEEtran}  

\end{document}